\AddToHook{begindocument/end}{\raggedbottom}
\AddToHook{env/thebibliography/begin}{\raggedright}
\AddToHook{package/aaai2027/after}{\RequirePackage{pdfpages}}
\AtEndDocument{\clearpage\includepdf[pages=-,pagecommand={},fitpaper=true,noautoscale=true]{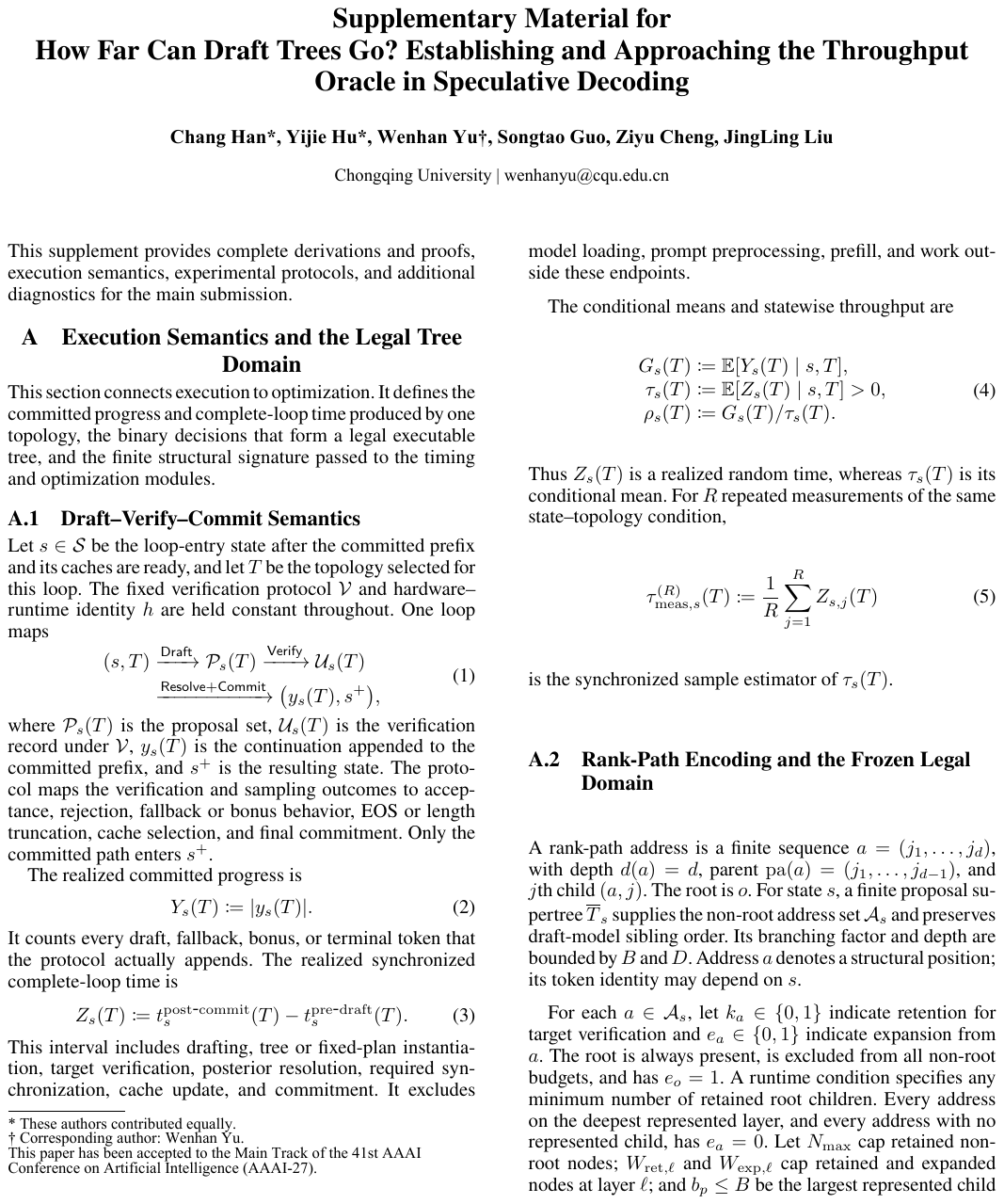}}
\documentclass[letterpaper]{article} 
\usepackage[preprint]{aaai2027} 
\usepackage[hyphens]{url} 
\usepackage{graphicx} 
\usepackage{natbib} 
\usepackage{caption} 
\usepackage{amsmath,amssymb,amsthm,mathtools}

\usepackage{booktabs}
\usepackage{multirow}
\usepackage{colortbl}
\usepackage{tabularx}
\usepackage{verbatim}
\definecolor{PosteriorKColor}{RGB}{246,248,250}
\definecolor{OracleColor}{RGB}{233,240,247}
\newcolumntype{C}{>{\centering\arraybackslash}X}
\newcolumntype{P}{>{\hsize=1.30\hsize\linewidth=\hsize\centering\arraybackslash}X}
\newcolumntype{R}{>{\hsize=1.05\hsize\linewidth=\hsize\centering\arraybackslash}X}
\newcolumntype{A}{>{\hsize=0.70\hsize\linewidth=\hsize\centering\arraybackslash}X}
\newcolumntype{L}{>{\hsize=0.95\hsize\linewidth=\hsize\centering\arraybackslash}X}

\usepackage{algorithm}
\usepackage{algorithmic}

\usepackage{tikz}
\usetikzlibrary{positioning}

\newtheorem{theorem}{Theorem}

\theoremstyle{definition}
\newtheorem{definition}{Definition}[section]

\newtheorem{problem}{Problem}[section]

\theoremstyle{remark}

\usepackage{newfloat}
\usepackage{listings}
\DeclareCaptionStyle{ruled}{labelfont=normalfont,labelsep=colon,strut=off} 
\floatstyle{ruled}
\newfloat{listing}{tb}{lst}{}
\floatname{listing}{Listing}

\title{ How Far Can Draft Trees Go? Establishing and Approaching \\ the Throughput Oracle in Speculative Decoding }

\author{
    Chang Han\equalcontrib,
    Yijie Hu\equalcontrib,
    Wenhan Yu\corresponding,
    Songtao Guo,
    Ziyu Cheng,
    JingLing Liu
}

\affiliations{
    Chongqing University\\
    Science City Campus, 55 Daxuecheng South Road, Chongqing 401331, China\\
    wenhanyu@cqu.edu.cn
}

\begin{document}

\maketitle
\begingroup\renewcommand{\thefootnote}{}\footnotetext{This paper has been accepted to the Main Track of the 41st AAAI Conference on Artificial Intelligence (AAAI-27).}\endgroup

\begin{abstract}

Speculative decoding accelerates autoregressive language models by verifying draft tokens in parallel, while tree-based variants further expose multiple candidate continuations to the target model. Existing tree-construction methods, however, optimize acceptance or expected progress without accounting for how topology affects the end-to-end latency of each decoding iteration. This objective mismatch can favor trees that accept more tokens but deliver lower actual throughput. We close this gap with a posterior statewise throughput Oracle that jointly accounts for committed progress and device-calibrated loop time. Over a finite executable proposal supertree, we formulate Oracle construction as a fractional optimization problem and solve it exactly using a mixed-integer linear representation of the latency model. To the best of our knowledge, this is the first exact offline method for selecting a throughput-optimal tree at each decoding state. However, the Oracle relies on posterior target outcomes and therefore cannot be used at deployment time. We further introduce a shared portfolio of at most $K$ reusable tree topologies and optimize it to retain as much of the Oracle's throughput as possible. We solve the single-topology case ($K{=}1$) exactly and develop an alternating algorithm for $K{>}1$ with monotonic improvement and finite termination. Across the three-model, five-workload comparison, our method improves throughput over Native EAGLE-3 by $9.2\%$ on average and up to $24.4\%$, and outperforms recent EAGLE-3-based extensions in most settings. These gains are achieved with only one frozen shared topology, which retains $94.45\%$ of the evaluated statewise-Oracle value; the $K{=}4$ topology portfolio retains $99.55\%$.

\end{abstract}

\section{Introduction}
\label{sec:introduction}

Autoregressive decoding remains a major bottleneck in large language model inference. Speculative decoding reduces this cost by using a lightweight draft model to propose candidate tokens for parallel verification by the target model~\cite{leviathan_fast_2023,chen_speculative_sampling_2023}. Tree-structured variants, including EAGLE~\cite{li_eagle_2024,li_eagle-2_2024,li_eagle-3_2025}, organize multiple continuations into a draft tree so that each target-model invocation can examine a richer candidate set. Importantly, tree topology affects both the number of tokens ultimately committed and the device time spent (i.e., drafting, tree construction and retrieval, target verification, and synchronization). End-to-end throughput therefore depends on the balance between committed progress and complete-loop device time.


\begin{figure}[t]
    \centering
    \includegraphics[width=\columnwidth]
    {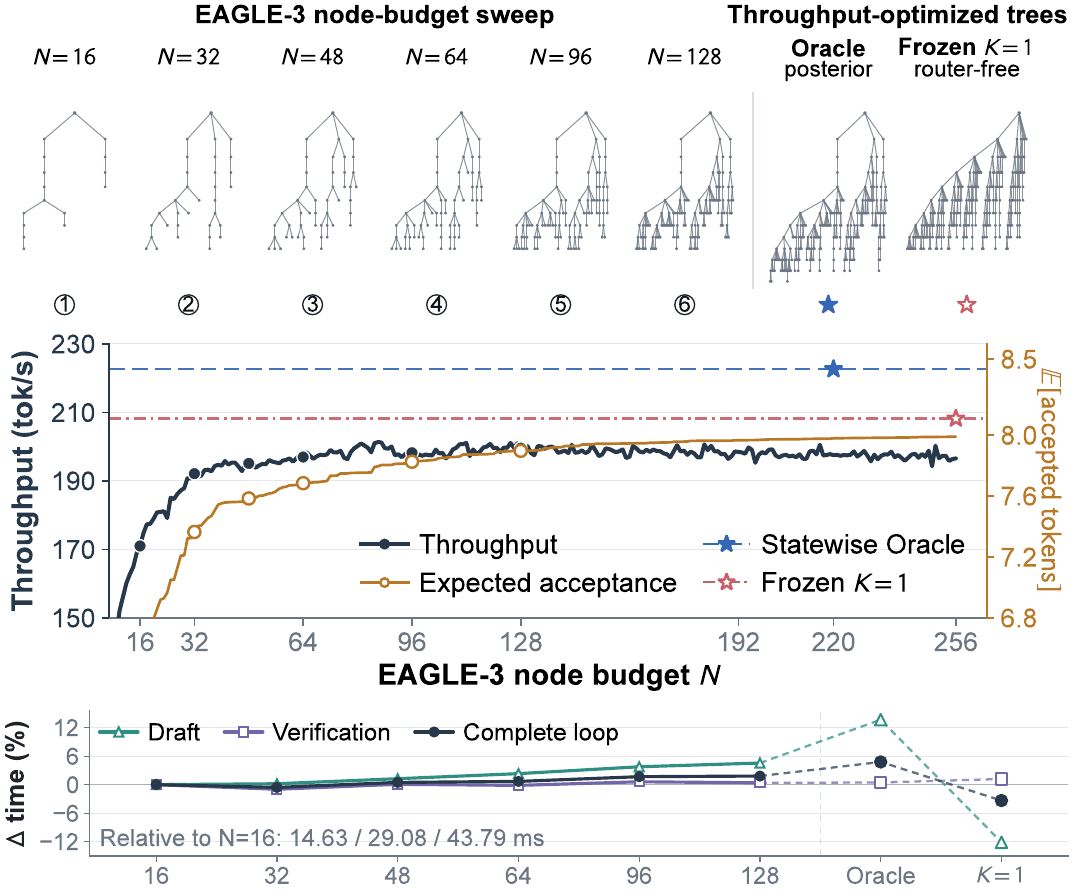}
    \caption{\textbf{Throughput and expected acceptance favor different
    draft trees.} Along the EAGLE-3 node-budget sweep, acceptance continues
    to rise after complete-loop throughput peaks, while the posterior
    statewise Oracle and frozen $K{=}1$ tree attain higher throughput.}
    \label{fig:motivation}
\end{figure}

 Existing tree-construction methods optimize acceptance-side proxies rather than end-to-end throughput. EAGLE-2 and EAGLE-3 construct dynamic trees from draft-model confidence~\cite{li_eagle-2_2024,li_eagle-3_2025}, whereas OPT-Tree maximizes expected acceptance length under a fixed node budget~\cite{wang-etal-2025-opt}. Although effective in practice, these objectives do not account for the full execution cost of a tree and therefore cannot guarantee throughput optimality. Figure~\ref{fig:motivation} shows this mismatch: acceptance can continue to increase even after measured throughput begins to decline. Empirical tuning may find a strong operating point, but cannot determine how far it is from the throughput optimum. We therefore directly optimize committed progress per unit of complete-loop device time and evaluate all approximations under this end-to-end objective.

Directly optimizing this throughput requires evaluating each candidate tree in terms of both committed progress and complete-loop time, but the two quantities pose different challenges. First, committed progress is unknown when the tree is selected because it depends on the current target-model state and is revealed only after verification. Draft-model confidence can guide candidate generation, but cannot determine which branches, especially deeper continuations, the target model will accept. Second, complete-loop time cannot be exhaustively profiled over the legal-tree space. It varies with topology, context, hardware, and runtime behavior, while the number of legal trees grows combinatorially. Thus, progress is unavailable before verification, whereas execution cost cannot be measured for every candidate tree.

We address these with two components, a certified offline throughput reference and a reusable topology portfolio:



\begingroup\rightskip=0pt plus 1em \textit{(1) Posterior statewise throughput Oracle:}
For each state $s$, posterior outcomes determine the committed progress $G_s(T)$, while a device-calibrated surrogate represents complete-loop time as $\tau_{\mathrm{opt},s}(T)$. We construct a finite proposal supertree $\overline T_s$ and let $\mathcal T(\overline T_s)$ denote its legal executable subtrees. Writing $\widetilde\rho_s(T)\coloneqq G_s(T)/\tau_{\mathrm{opt},s}(T)$, the Oracle selects$\textstyle T_s^\star\in \arg\max_{T\in\mathcal T(\overline T_s)} \widetilde\rho_s(T)$. We solve this fractional problem exactly via MILPs over that domain. Timing-representation and omitted-domain bounds quantify its gap to the full-domain reference.\par\endgroup

\textit{(2) Reusable topology portfolio:}
The Oracle depends on posterior outcomes and is therefore unavailable at deployment. We further show that its maximizing topology is an unstable supervision target: in low-margin states, even small value errors can cause a structurally distant but nearly equivalent tree to be selected as optimal. Rather than predicting one such combinatorial label per state, we optimize a portfolio over a common legal class $\mathcal F$; for recorded states $s_i$ weighted by $w_i$, its objective is $\textstyle
\mathcal P_K^\star\in
\arg\max_{\mathcal P\subseteq\mathcal F,\,|\mathcal P|\le K}
\sum_i w_i
\max_{T\in\mathcal P}
\widetilde\rho_{s_i}(T)$. The $K{=}1$ case yields an exactly optimized fixed tree for router-free deployment. For $K{>}1$, a generalized-Lloyd algorithm~\cite{lloyd1982least} alternates between state assignment and shared-tree optimization, with monotonic improvement and finite termination under exact block updates. Varying $K$ measures the adaptation beyond a single deployable tree.

Our main contributions are as follows:
\begin{itemize}
\item \textbf{Certified Throughput Oracle.} We present, to our knowledge, the first exact offline method for selecting a throughput-optimal draft tree at each recorded state. Our formulation certifies the optimum over a finite executable domain and bounds its gap to the full-domain reference.

\item \textbf{Reusable Tree Portfolio.} We show statewise Oracle topologies are unstable learning targets and instead optimize a portfolio of at most $K$ reusable trees to preserve Oracle throughput value. We solve one-tree portfolio ($\textstyle{K=1}$) and develop an alternating algorithm for $\textstyle{K>1}$ with monotonic improvement and finite termination.

\item \textbf{Router-Free Acceleration.} The optimized $K{=}1$ tree requires neither topology prediction nor routing. Across three models and five workloads, it improves throughput over Native EAGLE-3 by $9.2\%$ on average and up to $24.4\%$.
\end{itemize}

An anonymized implementation accompanies the submission; full code will be released upon publication.

\section{Related Work}
\label{sec:related-work}

Tree-structured speculative decoding makes candidate topology a first-class inference decision. SpecInfer~\cite{miao_specinfer_2024} established tree-based parallel verification, while Medusa~\cite{cai_medusa_2024} and EAGLE~\cite{li_eagle_2024} construct branching candidates through multiple heads and feature-level drafting; EAGLE-2/3 further adapt topology online using confidence-derived path values~\cite{li_eagle-2_2024,li_eagle-3_2025}. Later work increasingly targets deployment objectives beyond acceptance alone. OPT-Tree proves top-$n$ optimality for approximate expected acceptance with a time-aware depth rule, Sequoia combines fixed-budget progress optimization with hardware-aware depth search, and SpecDec++ and HeteroSpec adapt length, depth, or pruning before verification~\cite{wang-etal-2025-opt,chen_sequoia_2024,huang_specdecpp_2025,liu_heterospec_2026}. SMART, CaDDTree, and Yggdrasil further incorporate device cost, expected tokens per time, or profiled speedup~\cite{wang_smart_2026,zhang_caddtree_2026,guan_yggdrasil_2025}. These methods show that both adaptive coverage and runtime cost matter. However, throughput awareness is not certified throughput optimality: most formulations optimize a proxy, restrict tree growth, rely on fitted objectives, or search over operating points, without quantifying their gap to a full tree-decision Oracle under the final throughput objective.

\textbf{We close this loop by making throughput not a downstream tuning signal, but the quantity to be optimized and certified.} Verification-consistent progress and device-calibrated complete-loop time define a posterior statewise Oracle that is solved exactly over the declared tree domain. We then compress its value into at most $K$ reusable topologies, with $K{=}1$ yielding a router-free deployment, and express all remaining approximation and generalization errors on the same throughput scale. The result is a deployable tree with a quantified gap to the declared population true-throughput Oracle.

\section{Problem Formulation}

This section defines legal draft trees, the statewise throughput, and formulates the best statewise tree selection objective, finally showing why black-box evaluation is impractical.

\label{sec:problem-formulation}

\subsection{Legal Draft Trees and Statewise Throughput}
\label{sec:executable-trees}
We do not change the draft model's proposal order, because doing so changes the model's decision rule rather than the draft tree. We therefore first define the legal tree topologies under this fixed order, and then define statewise throughput to compare them. At state $s\in\mathcal S$, the draft model $\mathcal M_{\mathrm d}$ autoregressively constructs an ordered rooted tree $T=(V_T,E_T)$ with root $o_T$. Each non-root node $v$ represents a candidate token $x_v$ generated after its ancestor-token sequence $u_v$, with draft confidence $\textstyle p_s^{\mathrm d}(v)\coloneqq p_{\mathcal M_{\mathrm d}}(x_v\mid s,u_v)$. Sibling proposals are ranked by this confidence. Retained nodes are verified by the target model $\mathcal M_{\mathrm t}$, while expanded nodes additionally generate children.

\noindent
\begin{definition}[Legal draft tree]
\label{def:executable-tree}
A draft-tree topology is \emph{legal} if every retained non-root node has an expanded parent, the retained children of each parent are its top-$k$ proposals for some $k$, and every expanded non-root node is retained. \par\noindent
\makebox[\linewidth][c]{ %
\begin{tikzpicture}[
    baseline=(current bounding box.center),
    kept/.style={
        circle, fill=blue!65!black, text=white,
        minimum size=2.7mm, inner sep=0pt,
        font=\fontsize{5}{5}\selectfont
    },
    skipped/.style={
        circle, draw=gray, dashed, text=gray,
        minimum size=2.7mm, inner sep=0pt,
        font=\fontsize{5}{5}\selectfont
    },
    root/.style={
        circle, fill=blue!65!black,
        minimum size=2mm, inner sep=0pt
    },
    edge/.style={gray!65, line width=0.3pt},
    skipedge/.style={gray!65, dashed, line width=0.3pt}
]

\node[green!45!black, font=\scriptsize\bfseries, anchor=east]
    at (-0.58,-0.17) {$\checkmark$ Legal};

\node[root] (lr) at (0,0) {};
\node[kept]    (l1) at (-0.38,-0.34) {1};
\node[kept]    (l2) at ( 0.00,-0.34) {2};
\node[skipped] (l3) at ( 0.38,-0.34) {3};
\draw[edge]     (lr)--(l1);
\draw[edge]     (lr)--(l2);
\draw[skipedge] (lr)--(l3);

\node[root] (rr) at (1.42,0) {};
\node[kept]    (r1) at (1.04,-0.34) {1};
\node[skipped] (r2) at (1.42,-0.34) {2};
\node[kept]    (r3) at (1.80,-0.34) {3};
\draw[edge]     (rr)--(r1);
\draw[skipedge] (rr)--(r2);
\draw[edge]     (rr)--(r3);

\node[red!70!black, font=\scriptsize\bfseries, anchor=west]
    at (2.00,-0.17) {$\times$ Illegal};

\end{tikzpicture} %
}
\par

\noindent Let $\boldsymbol\beta=(B,\mathbf W_{\mathrm{ret}},\mathbf W_{\mathrm{exp}},D,N_{\max})$ collect the branching, per-layer width, depth, and node-budget limits. Together with the ranking-preserving rules above, these limits define the finite selectable domain $\mathcal T\equiv\mathcal T_{\boldsymbol\beta}$, whose linear representation is given in Section~\ref{sec:oracle-milp-solver}.
\end{definition}

After verification under protocol $\mathcal V$, the loop commits the accepted draft tokens and any protocol-defined additional progress. Legal trees are compared by this committed progress per unit of complete-loop device time.

\begin{definition}[Statewise throughput]
\label{def:committed-progress}
For tree $T$ at state $s$, let $Y_s(T)$ denote the committed progress and $Z_s(T)$ the synchronized device time from drafting onset through commit completion. Define $G_s(T)\coloneqq\mathbb E[Y_s(T)\mid s,T]$ and $\tau_s(T)\coloneqq\mathbb E[Z_s(T)\mid s,T]>0$. The statewise throughput is $\rho_s(T)\coloneqq\frac{G_s(T)}{\tau_s(T)}$.
\end{definition}

Thus, tree selection seeks the legal topology with the highest throughput at each state, and the next subsection formulates this objective over the workload distribution.

\subsection{Ideal State-Conditioned Throughput}
\label{sec:population-objective}

\begin{problem}[Ideal state-conditioned throughput]
\label{prob:population-throughput}
An ideal state-conditioned selector chooses the highest-throughput legal tree for each state. Its expected throughput over the workload distribution $\mathcal D$ is
\begin{equation}
    \eta_{\mathcal D}^{\star}\coloneqq\mathbb E_{S\sim\mathcal D}\!\left[\max\nolimits_{T\in\mathcal T}\rho_S(T)\right].
    \label{eq:population-optimum}
\end{equation}
\end{problem}

In practice, given sampled states $\mathcal D_n=\{s_i\}_{i=1}^n$, this objective becomes $\widehat\eta_n^\star\coloneqq\frac{1}{n}\sum_{i=1}^n\max_{T\in\mathcal T}\rho_{s_i}(T)$. The posterior Oracle in Section~\ref{sec:certified-statewise-oracle} targets the statewise maximization.

\subsection{Limits of Direct Black-Box Evaluation}
\label{sec:direct-optimization-barriers}

At each state, Problem~\ref{prob:population-throughput} seeks the highest-throughput legal tree. Direct execution reveals only the executed tree's noisy throughput, so the main difficulty is covering a large legal domain under measurement noise.

The legal domain can be exponential even when the tree size is fixed. Under $B\ge2$, $W_{\mathrm{ret}}\ge2$ and $W_{\mathrm{exp}}\ge1$, and maximum depth $D$, consider a depth-$m$ top-ranked spine and let $k=\lfloor m/2\rfloor$. Retaining a second-ranked side leaf at any $k$ of its $m$ levels produces $\binom{m}{k}$ different legal trees, all with $1+m+k$ nodes. Hence, whenever $1+m+k\le N_{\max}$, $N_{\boldsymbol\beta}\coloneqq|\mathcal T_{\boldsymbol\beta}|\ge\binom{m}{k}\ge 2^m/(m+1)=2^{\Omega(m)}$. Without additional structure relating their throughputs, exact worst-case identification requires evaluating all $N_{\boldsymbol\beta}$ trees. Thus, identifying a unique optimum with probability $1-\delta$ by uniform Monte Carlo requires $M\ge(1-\delta)N_{\boldsymbol\beta}=2^{\Omega(m)}$ distinct tree samples. Measurement noise further multiplies the execution cost through repeated evaluation; Appendix~C.1 gives the full bound and proof.

\section{Method}
\label{sec:method}

\subsection{Overview}
\label{sec:method-overview}



\begin{figure*}[t]
    \centering
    \includegraphics[width=0.96\textwidth]{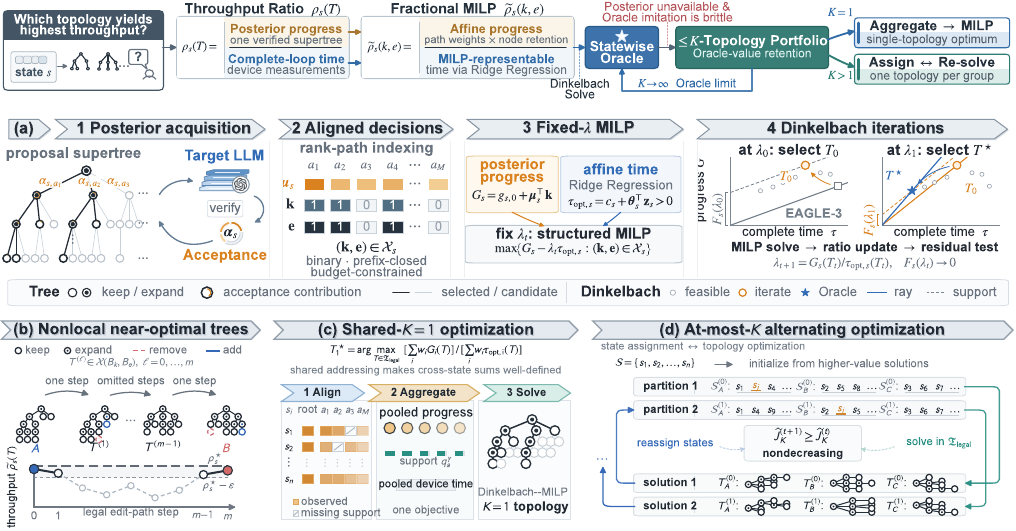}
\caption{ \textbf{From statewise Oracles to a device-calibrated at-most-$K$ topology portfolio.} The top strip summarizes the progression. (a) Posterior evidence and an MILP-compatible time surrogate define a fractional MILP solved by Dinkelbach iterations. (b) Structurally distant near-optima make statewise Oracle identities unstable. (c) $K{=}1$ aggregates rank-path evidence to optimize one shared topology. (d) General $K$ alternates state assignment and exact groupwise optimization. $K{=}1$ is router-free; $K{>}1$ measures posterior adaptation capacity. }
    \label{fig:method-overview}
\end{figure*}

To address Problem~\ref{prob:population-throughput}, our method proceeds in two offline stages, as summarized in Figure~\ref{fig:method-overview}. The statewise-Oracle stage contains four steps: \textbf{4.2-1} constructs a finite proposal supertree and reuses one posterior verification record to evaluate the progress of every legal executable subtree. \textbf{4.2-2} learns a positive, MILP-compatible surrogate for complete-loop device time. \textbf{4.2-3} combines progress, time, and executability constraints into a fractional integer program solved through Dinkelbach MILPs, and \textbf{4.2-4} establishes finite global convergence and a certified residual-based suboptimality bound.

The decision-compression stage turns these per-state Oracles into reusable topologies: \textbf{4.3-1} explains why near-tied but structurally distant Oracle trees create unstable prediction targets. \textbf{4.3-2} defines the at-most-$K$ portfolio and its throughput loss relative to the $K{=}n$ endpoint. \textbf{4.3-3} exactly optimizes the router-free $K{=}1$ topology by enumerating finite timing signatures, and \textbf{4.3-4} extends this solver to $K{>}1$ through alternating state assignment and groupwise optimization. This hierarchy quantifies how much the Oracle throughput can be retained using only $K$ reusable topologies.

\subsection{The Posterior Statewise Throughput Oracle}
\label{sec:certified-statewise-oracle}


We identify the highest-throughput legal tree for each recorded state. A shared posterior verification record evaluates every legal executable subtree of a finite proposal supertree. With a device-calibrated loop-time model, this yields a fractional integer program solved exactly by Dinkelbach MILPs.

\subsubsection{4.2-1 Finite Supertree and Posterior Reuse.}
\label{sec:supertree-linearization}

For each recorded state $s$, we expand a finite ranked proposal supertree $\overline T_s$. Its non-root address set $\mathcal A_s$ induces the candidate domain $\mathcal T(\overline T_s)\coloneqq \{T\in\mathcal T_{\boldsymbol\beta}:T\subseteq\overline T_s\}$, comprising the legal executable subtrees considered by the statewise solver. The supertree therefore provides a common finite domain, while legal trees outside its construction frontier contribute the omitted-domain error analyzed in Appendix~D.

For each $a\in\mathcal A_s$, let $k_a$ and $e_a$ indicate whether the node is retained or expanded (i.e.,  drafting continues from it). Let $\alpha_{s,b}$ denote the conditional probability that verification continues through address $b$. A retained node $a$ contributes one token only if verification succeeds along its entire root-to-$a$ path. Thus,
$\mu_{s,a}\coloneqq\prod\nolimits_{b\in\operatorname{path}(a)}\alpha_{s,b}$
is the posterior probability that the token at $a$ is committed. Once a shared verification record fixes $\{\mu_{s,a}\}_{a\in\mathcal A_s}$ for the proposal supertree, any feasible $k$ defines a legal subtree whose posterior expected progress is
\begin{equation}
G_s(k)=\gamma_{s,0}+
\sum\nolimits_{a\in\mathcal A_s}\mu_{s,a}k_a,
\label{eq:linear-posterior-progress}
\end{equation}
where $\gamma_{s,0}$ is the protocol-defined base progress, typically one token. Thus, every legal executable subtree can be evaluated from the same record without being executed separately.

\subsubsection{4.2-2 MILP-Compatible Device-Time Surrogate.}
\label{sec:device-calibrated-cost}

Under a fixed model-device-runtime setting $h$, the complete-loop time of a state-tree pair $(s,T)$ is represented by an unknown positive functional $\tau_s(T)$. We estimate it from sampled state--tree measurements and, for statewise optimization, express its tree-dependent terms using the binary variables $(k,e)$:
\begingroup
\begin{align}
\tau_{\mathrm{pred},s}(T)&=f_h\!\left(\phi_s(T)\right),
\label{eq:predicted-device-time}\\
\tau_{\mathrm{opt},s}(k,e)&=c_{h,s}+\sum\nolimits_j\theta_{h,s,j}\psi_j(k,e)\ge C_{\min}>0.
\label{eq:optimization-cost}
\end{align}
\endgroup
Here $\phi_s(T)$ describes the state and tree structure, $c_{h,s}$ absorbs the fixed setting and state terms, and $\psi_j(k,e)$ denotes MILP-representable structural features. If this representation is exact, $\tau_{\mathrm{opt},s}(k,e)=\tau_{\mathrm{pred},s}(T(k,e))$. Otherwise, we separately calibrate the representation error. Appendix~D.2 provides the implementation details.

\subsubsection{4.2-3 Structured Fractional Optimization.}
\label{sec:oracle-milp-solver}

We next impose the constraints required for $T(k,e)$ to be executable. For every non-root address $a$, every pair of consecutive siblings $a_j,a_{j+1}$ ordered by draft rank, and every layer $\ell$, we require
\begin{equation}
\begin{aligned}
    e_a
    &\le k_a,\quad
    k_a\le e_{\operatorname{pa}(a)},\quad
    k_{a_{j+1}}\le k_{a_j},\\
    \sum\nolimits_{a\in\mathcal A_s}k_a
    &\le N_{\max},\quad
    \sum\nolimits_{d(a)=\ell}
    \binom{k_a}{e_a}
    \preceq
    \binom{W_{\mathrm{ret},\ell}}
          {W_{\mathrm{exp},\ell}}.
\end{aligned}
    \label{eq:legal-tree-core}
\end{equation}
The first three constraints require an expanded node to be retained, the parent of every retained node to be expanded, and higher-ranked siblings to be retained before lower-ranked ones. The remaining constraints limit the total number of retained nodes and the retained and expanded widths at each layer. Together with fixed root activation, the bounds $(B,D)$, and runtime-buffer constraints, Equation~\eqref{eq:legal-tree-core} defines the finite legal set $\mathcal X_s\subseteq\{0,1\}^{2|\mathcal A_s|}$.

Over $\mathcal X_s$, the statewise Oracle solves:
\begingroup
\begin{align}
\widetilde\rho_s(k,e)&\coloneqq\frac{G_s(k)}{\tau_{\mathrm{opt},s}(k,e)},\notag\\
\widetilde\rho_s^\star&\coloneqq\max\nolimits_{(k,e)\in\mathcal X_s}\widetilde\rho_s(k,e)
\label{eq:statewise-fractional-program}\\
F_s(\lambda)&\coloneqq\max\nolimits_{(k,e)\in\mathcal X_s}\left\{G_s(k)-\lambda\tau_{\mathrm{opt},s}(k,e)\right\}.
\label{eq:dinkelbach-value}
\end{align}
\endgroup
Dinkelbach iterations~\cite{dinkelbach1967nonlinear} solve this fractional MILP offline. For fixed $\lambda$, Equation~\eqref{eq:dinkelbach-value} is an MILP. Starting from the ratio of any legal tree, the solver globally solves this MILP and updates $\lambda\leftarrow G_s(k)/\tau_{\mathrm{opt},s}(k,e)$. The iterations stop when $F_s(\lambda)=0$ or when the solver's absolute bound certifies the prescribed tolerance.

\subsubsection{4.2-4 Statewise Optimization Guarantees.}
\label{sec:statewise-guarantees}

Assume that $\mathcal X_s$ is finite and nonempty, $\tau_{\mathrm{opt},s}\ge C_{\min}>0$, and every scalarized MILP exactly encodes $G_s$, $\tau_{\mathrm{opt},s}$, and $\mathcal X_s$ and is solved globally. Exact Dinkelbach updates then strictly improve every nonterminal ratio and terminate finitely at a global maximizer of Equation~\eqref{eq:statewise-fractional-program}. For any feasible incumbent $(\widehat k,\widehat e)$, let $\widetilde\rho_s^{\mathrm{inc}} \coloneqq G_s(\widehat k)/ \tau_{\mathrm{opt},s}(\widehat k,\widehat e)$. A certified residual $F_s(\widetilde\rho_s^{\mathrm{inc}})\le\delta_s$ implies $0\le\widetilde\rho_s^\star-\widetilde\rho_s^{\mathrm{inc}} \le\delta_s/C_{\min}$. Appendix~D gives the complete proofs and MILP schema.

\subsection{From Oracles to the Topology Portfolio}
\label{sec:decision-compression}

The posterior statewise Oracle gives the best attainable throughput for each recorded state, but its maximizing topology is not a stable learning target. We therefore optimize an at-most-$K$ portfolio of reusable topologies as a finite, learnable approximation to statewise adaptation and measure how much statewise-Oracle throughput it retains.

\subsubsection{4.3-1 Instability of Oracle-Tree Selection.}
\label{sec:oracle-instability}

When the throughput gap between the best tree and its competitors is small, minor estimation errors can change the statewise Oracle selection. These near-optimal trees may also be far apart under tree edit distance, as illustrated in Figure~\ref{fig:method-overview}(b). Appendix~B.2 quantifies this effect using the diameter of the near-optimal set. Predicting the exact Oracle tree therefore creates an unstable target. We instead optimize a small portfolio of reusable topologies to retain as much statewise-Oracle throughput as possible.

\subsubsection{4.3-2 The At-Most-$K$ Topology Portfolio.}
\label{sec:k-template-objective-def}

Let $s_1,\ldots,s_n$ be recorded states with weights $w_i\geq0$ and $\sum_iw_i=1$. Let $\mathcal F\subseteq\mathcal T$ be a common finite class of legal topologies on a shared rank-path address set $\mathcal A$, with binary retain--expand encoding $\mathcal X$ such that $\mathcal F=\{T(k,e):(k,e)\in\mathcal X\}$. For state $s_i$, abbreviate $G_i\equiv G_{s_i}$ and $\tau_{\mathrm{opt},i}\equiv\tau_{\mathrm{opt},s_i}$, and let $\mu_{i,a}$ denote the direct or support-adjusted posterior progress coefficient of $a\in\mathcal A$. Define $\widetilde\rho_i(T)\coloneqq G_i(T)/\tau_{\mathrm{opt},i}(T)$ and $\widetilde\rho_i^\star\coloneqq \max_{T\in\mathcal F}\widetilde\rho_i(T)$. We optimize at most $K$ reusable topologies and assign each state to one.

\begin{definition}[At-most-$K$ portfolio]
\label{def:k-template-objective}\leavevmode\newline
For $\mathbf T=(T_1,\ldots,T_K)\in\mathcal F^K$ and an assignment $r:[n]\to[K]$ that may leave slots unused, define
\begin{equation}
\widehat J_K^\star\coloneqq
\max\nolimits_{\mathbf T,\,r}
\sum\nolimits_{i=1}^{n}w_i\widetilde\rho_i\!\left(T_{r(i)}\right).
\label{eq:k-template-objective}
\end{equation}
\end{definition}

Because unused slots are permitted, the feasible portfolios are nested:
\begin{equation}
\widehat J_1^\star\!\leq\!
\widehat J_K^\star\!\leq\!
\widehat J_{K'}^\star\!\leq\!
\widehat J_n^\star=
\sum\nolimits_{i=1}^{n}w_i\widetilde\rho_i^\star,
\quad
1\leq K\leq K'\leq n.
\label{eq:k-nesting}
\end{equation}
Here $K{=}1$ uses one topology for all states, whereas $K{=}n$ permits each state to attain its surrogate optimum in $\mathcal F$; hence $\widehat J_n^\star-\widehat J_K^\star$ is the value lost to the at-most-$K$ restriction. When $w_i=1/n$, $\mathcal F=\mathcal T$, and $\widetilde\rho_i=\rho_{s_i}$, $\widehat J_n^\star$ coincides with $\widehat\eta_n^\star$ in Problem~\ref{prob:population-throughput}; otherwise, it is the corresponding finite surrogate endpoint.

\subsubsection{4.3-3 Shared $K{=}1$ Topology Optimization.}
\label{sec:exact-k1}

At $K{=}1$, all states share one $(k,e)\in\mathcal X$. Assume that $\tau_{\mathrm{opt},i}(k,e)$ depends on the topology only through $q=z(k,e)\in\mathcal Q\coloneqq z(\mathcal X)$. Write $\mathcal X_q\coloneqq\{(k,e)\in\mathcal X:z(k,e)=q\}$ and $c_{i,q}\coloneqq\tau_{\mathrm{opt},i}(k,e)>0$ for $(k,e)\in\mathcal X_q$. Then
\begingroup
\begin{equation}
\begin{aligned}
\widehat J_1^\star
&=\!\max_{T\in\mathcal F}\!\sum_i w_i\widetilde\rho_i(T)
\\
&=\!\max_{(k,e)\in\mathcal X}\!\sum_i w_i\!
\frac{
    \gamma_{i,0}
    +\!
    \sum_{a\in\mathcal A}\mu_{i,a}k_a
}{
    \tau_{\mathrm{opt},i}(k,e)
}
\\
&=
\!\max_{q\in\mathcal Q}\!
\max_{(k,e)\in\mathcal X_q}\!
\left(
\sum_i\frac{w_i\gamma_{i,0}}{c_{i,q}}
+\!\sum_{a\in\mathcal A}k_a\!\sum_i\frac{w_i\mu_{i,a}}{c_{i,q}}
\right).
\label{eq:shared-k1-sum-of-ratios}
\end{aligned}
\end{equation}
\endgroup
For fixed $q$, the denominators are constant and the inner problem is an MILP; enumerating $\mathcal Q$ and retaining the best solution therefore gives the exact $K{=}1$ optimum.

\begin{theorem}[Exact shared $K{=}1$ optimization]
\label{thm:shared-signature-milp}
Suppose $\mathcal Q=z(\mathcal X)$ is finite and $c_{i,q}\geq C_{\min}>0$ for every state $i$ and range element $q$. Then Equation~\eqref{eq:shared-k1-sum-of-ratios} is exactly equivalent to an MILP over the shared tree variables and a finite one-hot encoding of $q\in\mathcal Q$; Appendix~E gives a lifted-MILP formulation and proof.
\end{theorem}

Under incomplete posterior support, support-sensitive estimates replace the unobserved $\mu_{i,a}$ coefficients without changing the MILP form; Appendix~F gives the estimator and probability-flow correction.

\paragraph{Finite-sample generalization.} For a fixed finite topology class, the empirical shared $K{=}1$ solution generalizes at the standard finite-class rate, up to optimization error. Appendix~E gives the full bound.

Held-out complete-loop measurements select and freeze one shared $K{=}1$ topology. Token generation and target verification remain state dependent, but online execution invokes no Oracle, surrogate, solver, or topology selector.

\subsubsection{4.3-4 Alternating Optimization ($K{>}1$).}
\label{sec:k-general}

For $K>1$, let $I_\kappa(r)\coloneqq\{i:r(i)=\kappa\}$. We alternate exact state assignment and groupwise tree optimization:
\begin{equation}
\begin{aligned}
r(i)&\in\arg\max_{\kappa\in[K]}\widetilde\rho_i(T_\kappa),\\
T_\kappa&\in\arg\max_{T\in\mathcal F}
\sum\nolimits_{i\in I_\kappa(r)}w_i\widetilde\rho_i(T).
\end{aligned}
\label{eq:k-block-updates}
\end{equation}
The first block assigns each state to its best current tree; the second applies the $K{=}1$ solver to each induced group. Each block is nondecreasing, and the finite decision space yields finite termination at a block-coordinate-stable solution. Appendix~E gives the proof and generalization bound. Increasing $K$ retains weakly more statewise-Oracle value but enlarges the finite-data decision class.

\begin{figure*}[!t]
    \centering
    \includegraphics[width=\textwidth]{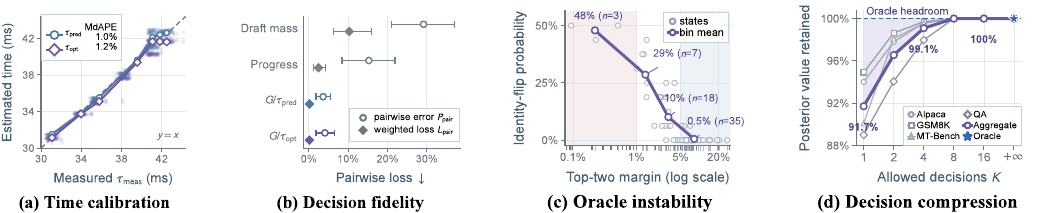}
    \caption{\textbf{Timing fidelity, Oracle instability, and decision compression.} (a) Device-time estimates versus held-out measurements. (b) Pairwise selection error and throughput-gap-weighted loss; bars show 95\% request-cluster bootstrap intervals. (c) Oracle-label flips versus the top-two throughput margin. (d) Statewise-Oracle value retained by an at-most-$K$ portfolio. $K{>}1$ results are offline analyses.}
    \label{fig:objective-fidelity}
    \label{fig:decision-compression}
\end{figure*}

\begin{table*}[!t]
    \centering
    \begingroup
\small
    \setlength{\tabcolsep}{0.25pt}
    \renewcommand{\arraystretch}{1.00}
    \begin{tabularx}{\textwidth}{@{}p{0.72in}p{0.64in}*{5}{>{\centering\arraybackslash}p{0.30in}>{\centering\arraybackslash}p{0.245in}>{\centering\arraybackslash}X}@{}}
        \toprule
        Setting & Method
        & \multicolumn{3}{c}{QA}
        & \multicolumn{3}{c}{GSM8K}
        & \multicolumn{3}{c}{Alpaca}
        & \multicolumn{3}{c}{CNN/DM}
        & \multicolumn{3}{c}{Mean} \\
        \cmidrule(lr){3-5}\cmidrule(lr){6-8}
        \cmidrule(lr){9-11}\cmidrule(lr){12-14}
        \cmidrule(l){15-17}
        & & TPS & Spd. & AL/Time
          & TPS & Spd. & AL/Time
          & TPS & Spd. & AL/Time
          & TPS & Spd. & AL/Time
          & TPS & Spd. & AL/Time \\
        \midrule

        & Native
        & 110.1 & 3.13 & 5.59/46.5
        & 137.0 & 3.86 & 6.44/46.7
        & 143.1 & 4.07 & 6.88/46.5
        & 116.8 & 3.33 & 5.46/46.9
        & 126.7 & 3.60 & 6.09/46.7 \\
        & GS
        & 116.7 & 3.32 & 5.92/46.6
        & 148.4 & 4.19 & 6.95/46.4
        & 153.6 & 4.36 & 7.50/46.4
        & 121.8 & 3.47 & 5.86/48.2
        & 135.1 & 3.83 & 6.56/46.9 \\
        & LTD
        & 115.6 & 3.29 & 6.06/48.2
        & 142.3 & 4.01 & 7.13/49.8
        & 152.0 & 4.32 & 7.72/49.2
        & 121.1 & 3.45 & 5.96/49.1
        & 132.8 & 3.77 & 6.72/49.1 \\
        & \textbf{Ours $K{=}1$}
        & \textbf{118.1} & \textbf{3.36} & 5.71/44.1
        & \textbf{149.4} & \textbf{4.21} & 6.62/44.1
        & \textbf{156.5} & \textbf{4.45} & 7.10/44.0
        & \textbf{122.0} & \textbf{3.47} & 5.58/46.4
        & \textbf{136.5} & \textbf{3.87} & 6.25/44.6 \\
        \rowcolor{PosteriorKColor}\cellcolor{white}
        & \textit{Post. $K{=}8$}
        & 141.0 & 4.01 & 5.86/38.9
        & 170.4 & 4.81 & 6.86/40.4
        & 174.9 & 4.97 & 7.31/40.9
        & 148.5 & 4.23 & 5.77/38.9
        & 158.7 & 4.50 & 6.45/39.7 \\
        \rowcolor{OracleColor}\cellcolor{white}\multirow{-6}{0.72in}{\shortstack[l]{Llama-3.1-8B\\H800, $T{=}0$}}
        & \textbf{Oracle}
        & 141.8 & 4.03 & 6.29/43.2
        & 171.4 & 4.83 & 7.44/44.0
        & 187.8 & 5.33 & 8.20/44.5
        & 150.2 & 4.28 & 6.18/41.2
        & 162.8 & 4.62 & 7.03/43.2 \\

        \midrule
        & Native
        & 105.5 & 3.18 & 5.10/48.4
        & 133.2 & 4.01 & 6.59/48.0
        & 130.1 & 3.94 & 6.46/48.1
        & 127.3 & 3.89 & 6.84/47.9
        & 124.0 & 3.76 & 6.25/48.1 \\
        & GS
        & 105.0 & 3.16 & 6.02/56.7
        & 137.6 & 4.14 & 8.02/56.1
        & 134.4 & 4.08 & 7.93/56.8
        & 128.7 & 3.94 & 8.23/58.0
        & 126.4 & 3.83 & 7.55/56.9 \\
        & \textbf{Ours $K{=}1$}
        & \textbf{106.8} & \textbf{3.22} & 4.91/45.6
        & \textbf{140.5} & \textbf{4.23} & 6.43/44.9
        & \textbf{135.3} & \textbf{4.10} & 6.29/45.6
        & \textbf{132.8} & \textbf{4.06} & 6.50/49.5
        & \textbf{128.9} & \textbf{3.90} & 6.03/46.4 \\
        \rowcolor{PosteriorKColor}\cellcolor{white}
        & \textit{Post. $K{=}8$}
        & 140.2 & 4.23 & 5.46/39.6
        & 176.0 & 5.30 & 7.39/41.5
        & 173.0 & 5.25 & 7.28/41.5
        & 162.9 & 4.98 & 7.41/45.8
        & 163.0 & 4.94 & 6.89/42.1 \\
        \rowcolor{OracleColor}\cellcolor{white}\multirow{-5}{0.72in}{\shortstack[l]{Vicuna-13B\\H800, $T{=}0$}}
        & \textbf{Oracle}
        & 153.5 & 4.63 & 6.25/42.3
        & 183.9 & 5.53 & 8.11/43.5
        & 192.4 & 5.83 & 8.84/45.0
        & 191.3 & 5.85 & 8.29/43.4
        & 180.3 & 5.46 & 7.87/43.6 \\

        \midrule
        & Native
        & 28.2 & 1.71 & 2.30/78.8
        & 40.9 & 2.54 & 3.40/83.8
        & 27.9 & 1.76 & 2.47/91.0
        & 26.5 & 1.61 & 2.15/79.4
        & 30.9 & 1.91 & 2.58/83.2 \\
        & GS
        & 30.2 & 1.83 & 2.34/75.0
        & 47.0 & 2.93 & 3.55/75.2
        & 33.5 & 2.12 & 2.49/74.4
        & 27.6 & 1.68 & 2.18/77.4
        & 34.6 & 2.14 & 2.64/75.5 \\
        & \textbf{Ours $K{=}1$}
        & \textbf{32.0} & \textbf{1.94} & 2.45/75.4
        & \textbf{49.3} & \textbf{3.07} & 3.69/75.1
        & \textbf{34.7} & \textbf{2.19} & 2.59/76.0
        & \textbf{29.3} & \textbf{1.78} & 2.26/78.6
        & \textbf{36.3} & \textbf{2.25} & 2.75/76.3 \\
        \rowcolor{PosteriorKColor}\cellcolor{white}
        & \textit{Post. $K{=}8$}
        & 38.2 & 2.32 & 2.56/65.6
        & 58.7 & 3.66 & 3.97/67.8
        & 42.0 & 2.65 & 2.75/65.5
        & 34.7 & 2.12 & 2.36/68.9
        & 43.4 & 2.69 & 2.91/67.0 \\
        \rowcolor{OracleColor}\cellcolor{white}\multirow{-5}{0.72in}{\shortstack[l]{Qwen3-32B\\H800, $T{=}0$}}
        & \textbf{Oracle}
        & 37.8 & 2.30 & 2.51/64.7
        & 58.1 & 3.62 & 3.82/66.1
        & 43.1 & 2.72 & 2.70/65.6
        & 36.4 & 2.22 & 2.34/64.4
        & 43.8 & 2.71 & 2.84/65.2 \\

        \midrule
        & Native
        & 80.9 & 2.32 & 3.75/47.3
        & 117.6 & 3.35 & 4.01/47.3
        & 114.4 & 3.29 & 5.36/47.5
        & 88.6 & 2.54 & 4.30/48.6
        & 100.4 & 2.87 & 4.35/47.7 \\

        & GS
        & 83.1 & 2.38 & 4.29/51.2
        & 112.8 & 3.21 & 3.44/50.7
        & 118.9 & 3.42 & 6.10/51.3
        & 93.2 & 2.67 & 4.42/51.4
        & 102.0 & 2.92 & 4.56/51.2 \\

        & \textbf{Ours $K{=}1$}\textsuperscript{e}
        & 81.2 & 2.33 & 3.27/47.6
        & 120.4 & 3.43 & 4.02/47.7
        & 115.5 & 3.32 & 5.01/47.9
        & 93.3 & 2.67 & 4.57/49.2
        & 102.6 & 2.94 & 4.22/48.1 \\

        & \textbf{Ours $K{=}1$}\textsuperscript{f}
        & \textbf{87.4} & \textbf{2.50} & 3.18/44.3
        & \textbf{122.8} & \textbf{3.50} & 4.49/44.2
        & \textbf{122.6} & \textbf{3.52} & 5.60/44.9
        & \textbf{100.7} & \textbf{2.89} & 4.63/46.3
        & \textbf{108.4} & \textbf{3.10} & 4.47/44.9 \\

        \rowcolor{PosteriorKColor}\cellcolor{white}
        & \textit{Post. $K{=}8$}
        & 96.0 & 2.75 & 4.20/43.1
        & 145.3 & 4.14 & 5.67/41.2
        & 137.8 & 3.96 & 5.90/41.7
        & 120.2 & 3.45 & 4.78/39.8
        & 124.8 & 3.57 & 5.14/41.5 \\

        \rowcolor{OracleColor}\cellcolor{white}\multirow{-6}{0.72in}{\shortstack[l]{Llama-3.1-8B\\H800, $T{=}1$}}
        & \textbf{Oracle}
        & 113.7 & 3.26 & 4.28/38.1
        & 152.7 & 4.35 & 4.48/38.9
        & 155.1 & 4.46 & 6.51/42.6
        & 131.8 & 3.78 & 5.28/40.0
        & 138.3 & 3.96 & 5.14/39.9 \\

        \bottomrule
    \end{tabularx}
    \endgroup

\caption{\textbf{Representative online results and posterior headroom.} Cells give prompt-mean throughput (TPS), speedup over target-only autoregressive decoding (Spd.), and mean accepted draft tokens / synchronized loop time in ms (AL/Time); Mean is the unweighted average over four workloads. Bold TPS/Spd. marks the best online method. Shading denotes measured posterior $K{=}8$ and statewise-Oracle references. Superscripts (e)/(f) denote transfer from $T{=}0$ and refitting at $T{=}1$.}
    \label{tab:main-results}


\end{table*}

\begin{figure*}[!t]
    \centering
    \includegraphics[width=\textwidth]{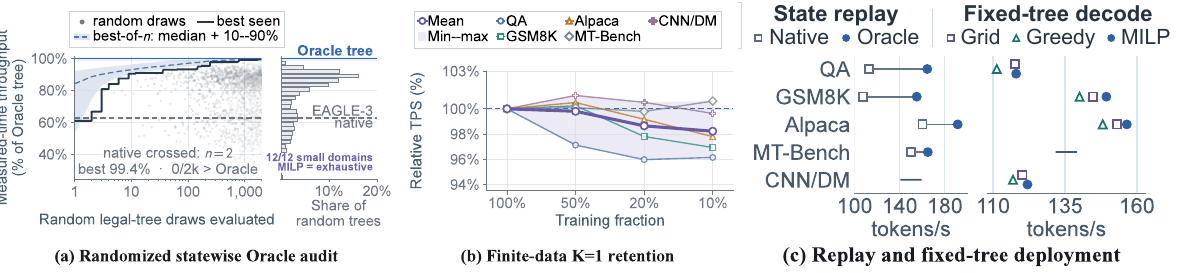}
\caption{\textbf{Optimization reliability, training-data efficiency, and topology comparisons.} (a) Measured replay of 2,000 i.i.d. legal-tree draws at one frozen $T{=}1$ HumanEval state, plus MILP--enumeration agreement on 12 tractable subdomains. (b) Per-workload online TPS across $10$--$100\%$ training fractions, normalized to the $100\%$-data fit on a common evaluation subset; shading spans five workloads. The full-data reference overlaps evaluation. (c) Left: Native and eight-tree Oracle replay on 32 prefix-matched states. The Oracle selects by modeled throughput in each state. Right: Full80 decode TPS point estimates for measurement-selected Grid and Greedy and historical MILP. Runs come from separate batches, and tree sizes or depths vary. Dashes mark unmeasured workloads.}
    \label{fig:additional-audits}
\end{figure*}

\section{Experiments}
\label{sec:experiments}

\subsection{Experimental Setup}
\label{sec:experiment-setup}

We evaluate EAGLE-3~\cite{li_eagle-3_2025} draft--target pairs for Llama-3.1-8B~\cite{grattafiori_llama_2024}, Vicuna-13B~\cite{chiang_vicuna_2023}, and Qwen3-32B~\cite{yang_qwen3_2025} across multiple hardware platforms, including H800, Spark, and Ascend 910B, at sampling temperatures $T\in\{0,1\}$ and on six datasets: QA~\cite{kwiatkowski_natural_2019}, GSM8K~\cite{cobbe_training_2021}, Alpaca~\cite{taori_alpaca_2023}, CNN/DailyMail~\cite{nallapati_abstractive_2016}, HumanEval~\cite{chen_evaluating_2021}, and MT-Bench~\cite{zheng_judging_2023}. Table~\ref{tab:main-results} presents representative settings; complete results across the evaluated model, device, temperature, and dataset configurations appear in Appendix~H. We compare our frozen $K{=}1$ tree with native EAGLE-3 and two EAGLE-3-based extensions, greedy search (GS) and LTD~\cite{zhang_learning_2025}. The $K{=}8$ portfolio and posterior statewise Oracle provide posterior references. Each deployed $K{=}1$ tree is constructed offline, selected on held-out complete-loop measurements, and evaluated on disjoint test prompts.

\subsection{Experimental Results}
\label{sec:experimental-results}

\paragraph{End-to-end throughput.}
\label{sec:main-online-result}

At $T{=}0$, the frozen $K{=}1$ tree is the strongest online method in all $12$ setting--workload pairs (Table~\ref{tab:main-results}). Relative to native EAGLE-3, mean throughput rises from $126.7$ to $136.5$ tokens/s for Llama-3.1-8B ($+7.7\%$), $124.0$ to $128.9$ for Vicuna-13B ($+4.0\%$), and $30.9$ to $36.3$ for Qwen3-32B ($+17.5\%$). Across the complete five-workload evaluation, the frozen tree exceeds Native in all $15$ model--workload cells, with pointwise gains of $1.3\%$--$24.4\%$, and has the highest reported online TPS in $10$ cells; complete results appear in Appendix~H. At $T{=}1$, the tree fitted at $T{=}0$ remains above Native on all five workloads, while temperature-specific refitting improves the displayed four-workload mean from $102.6$ to $108.4$ tokens/s ($+5.7\%$).

\paragraph{Throughput-relevant fidelity of the time functional.}
\label{sec:objective-fidelity}

We evaluate the time accuracy and throughput-ordering fidelity of $\tau_{\mathrm{pred}}$ and $\tau_{\mathrm{opt}}$. Both achieve approximately $1\%$ median absolute percentage error on held-out samples in Figure~\ref{fig:objective-fidelity}(a). Panel (b) compares all same-state pairs with at least a $1\%$ measured throughput margin, counting proxy ties as half-errors and normalizing weighted loss by the total measured margin. Pairwise reversal falls from $29.2\%$ for draft mass and $15.3\%$ for progress alone to $3.7\%$ for $G/\tau_{\mathrm{pred}}$ and $4.1\%$ for $G/\tau_{\mathrm{opt}}$; the corresponding weighted losses are $10.3\%$, $2.5\%$, $0.22\%$, and $0.21\%$. Thus $\tau_{\mathrm{pred}}$ minimizes reversals, whereas $\tau_{\mathrm{opt}}$ minimizes margin-weighted loss; both outperform the draft-mass and progress-only baselines.

\paragraph{Oracle instability and decision compression.}
\label{sec:adaptation-experiment}


Figure~\ref{fig:decision-compression}(c) evaluates the stability of statewise Oracle labels under perturbations. Near ties are common: $45.3\%$ of states have a top-two throughput margin below $5\%$. Among them, $79.3\%$ undergo at least one label flip, but the median posterior-throughput loss after a flip is only $2.43\%$. Exact Oracle trees are therefore unstable supervision targets. Panel (d) measures the evaluated Oracle value retained by at most $K$ reusable decisions. $K{=}1$ retains $91.7\%$, while $K{=}4$ retains $99.1\%$. Thus a small decision class preserves most Oracle value, while larger $K$ quantifies posterior adaptation headroom.

\paragraph{Oracle reliability, data efficiency, and gain attribution.}
\label{sec:additional-audits}

Figure~\ref{fig:additional-audits}(a) audits the selected statewise Oracle through random search. The running best quickly exceeds the Native EAGLE-3 tree, but none of the $2{,}000$ sampled legal trees surpasses the Oracle; the best reaches $99.4\%$ of its measured throughput. Exact agreement with exhaustive enumeration on all $12$ tractable subdomains further verifies the solver's correctness on small, fully enumerable domains.

Figure~\ref{fig:additional-audits}(b) shows that the $K{=}1$ result is stable with limited training data. With only $10\%$ of the data, mean relative TPS remains $98.2\%$, with a workload range of $96.1\%$--$100.6\%$; the corresponding means at $20\%$ and $50\%$ are $98.6\%$ and $99.8\%$. Thus the shared tree can be recovered reliably from a small training set.

Figure~\ref{fig:additional-audits}(c) compares two replay policies and three fixed-tree search methods. On 32 prefix-matched states, the eight-tree Oracle replay yields 168.74 TPS versus 131.33 for Native replay. On four Full80 workloads, Grid, Greedy, and historical MILP average 133.93, 129.13, and 136.49 TPS, respectively. Grid and Greedy select trees by measuring throughput. Earlier Full80 results informed MILP tree adoption on three of these workloads. Appendix~H.16 separately reports a $K{=}1$ gain of $18.5\%$ over a matched-budget control at loop 8. Table~\ref{tab:main-results} reports the end-to-end deployment gains.

\section{Analysis}
\label{sec:analysis-limitations}

The nested portfolio values characterize decision compression. $K$ controls the number of reusable topologies, and $K{=}1$ yields one topology for router-free deployment. The portfolio also provides a compact action space for pre-verification routing. We study this direction with reinforcement learning in concurrent work and demonstrate its effectiveness. Device dependence enters through the calibrated time functional. Recalibration can therefore refresh the structural decision offline while leaving online verification unchanged. Detailed conditions and error decomposition appear in the supplementary material.

\section{Conclusion}
\label{sec:conclusion}

We revisit draft-tree design through its end-to-end objective: committed progress per complete device time. We express posterior progress and device-calibrated complete-loop time in binary topology variables and solve their ratio exactly with Dinkelbach--MILP. This yields the first exact solver for the posterior statewise throughput Oracle over a finite domain of executable topologies. We further formulate an at-most-$K$ topology portfolio that converts unstable statewise Oracle labels into a small set of reusable topologies.

Across models, hardware platforms, temperatures, and workloads, the frozen $K{=}1$ topology consistently improves end-to-end throughput over Native EAGLE-3 and often outperforms strong recent EAGLE-3-based extensions. Across the complete three-model, five-workload comparison, it improves throughput over Native by $9.2\%$ on average and up to $24.4\%$. Posterior evaluation further shows that shared $K{=}1$ topology retains $91.7\%$ of the evaluated statewise-Oracle value, while the $K{=}4$ topology portfolio retains $99.1\%$.

The finite portfolio therefore supports training-free deployment through one shared topology and provides a compact decision space for learnable online adaptation.

\bibliography{aaai2027}

\appendix

\end{document}